# From Treatment Diary of Frozen Shoulder to Knowledge Graph: LLM-Based Information Extraction

Leye Zhang[1]，Shijiao Tang[1,*]，Hongjun Zhang[2]

（1. Nanjing Audit University Jinshen College, Nanjing, 210023, China;

2. Wanshi Antecedence Digital Intelligence Traffic Technology Co., Ltd, Nanjing, 210016, China）

**Abstract:** Taking a ten-year treatment diary of frozen shoulder written by the third author as the data source, this paper uses a large language model (LLM) to perform information extraction and construct a frozen shoulder knowledge graph. Each extracted record takes a fixed four-field form (thing, disease, effect, record), in which “thing” denotes drugs, foods, behaviors and other factors acting on the disease, “disease” is confined to frozen shoulder and triceps brachii soreness, and “effect” is confined to effective, ineffective and aggravating; each record quotes the corresponding original sentence verbatim so that it can be traced back manually. The 4232-character diary is split at paragraph boundaries into 6 chunks, each of which is sent to the cloud-based Doubao LLM to output a JSON array; the whole extraction takes 43 s and yields 127 records. The records are then written into the Neo4j graph database with MERGE statements, forming a knowledge graph of 103 nodes and 127 relationships. The results show that a colloquial treatment diary can be converted, through information extraction with a general-purpose LLM, into a visualizable and queryable knowledge graph.

## 1 Introduction

Frozen shoulder (also known as adhesive capsulitis) is a common condition among middle-aged and older people. While treating his own frozen shoulder, the third author, Zhang Hongjun, jotted down his hospital visits, medications, treatment effects and personal reflections as they happened. Over ten years these notes grew into a treatment diary of 4,232 Chinese characters. The pain point is that the diary reads like a running account: its content is disorganized and difficult to analyze, and it cannot directly answer a question such as “all factors effective for frozen shoulder”. The author therefore needed a method that turns the unstructured diary into structured information. As the saying goes, “a picture is worth a thousand words”; a knowledge graph is the key to this pain point.

knowledge graph is a technique that represents knowledge in a graph structure, whose core elements are entities and the relationships between them[1]. The diary, for instance, contains the following passage: “On 25 May 2021, parallel-bar exercise was forbidden because it triggered frozen shoulder, whereas pull-ups did not. Estazolam, a sleeping pill, triggers frozen shoulder, and one tramadol tablet is needed to relieve the pain. ” This passage is expressed by the knowledge graph below:

Leye Zhang（2003—），Male，Students of Data Science and Big Data Technology in Class of 2024 (college-to-university transfer program)

[*]Corresponding author: Shijiao Tang（1993—），Male，Lecturer，Research direction: Big data and Artificial intelligence.

E-mail：453412505@QQ.com

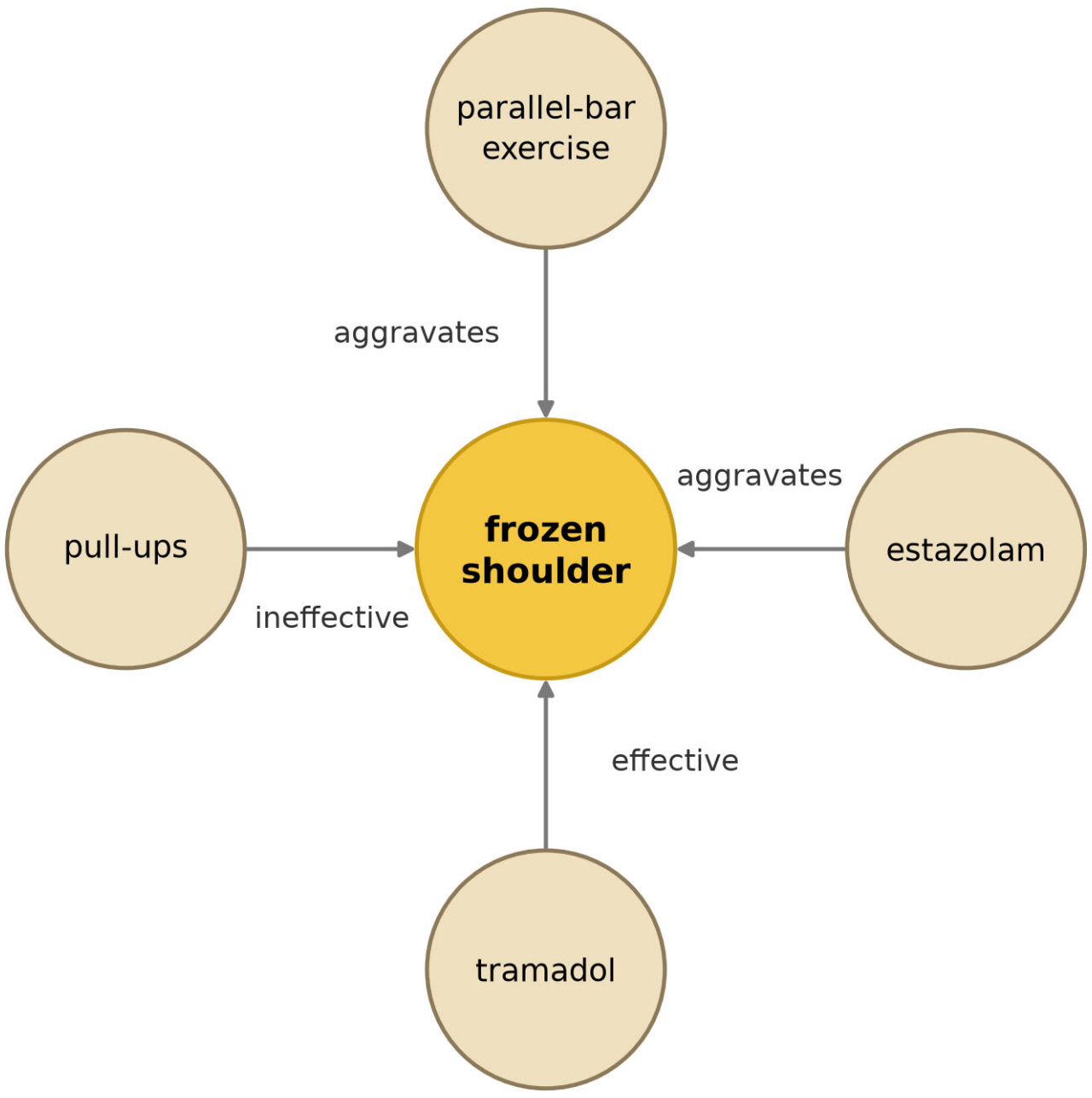

**Fig.1 An example of expressing information by knowledge graph**

Clearly, for human readers the graphical form in Fig.1 conveys the information far better than the corresponding text does. Knowledge graph compresses a large body of textual information into a single image. It is often said online that “the human brain processes images 60,000 times faster than text”. Related scientific studies show that visual information enters the visual system in parallel, so that a viewer can grasp the overall gist in a single fixation, whereas reading requires serial, word-by-word decoding; this is the fundamental reason why a graph has an advantage in “giving the conclusion quickly”[2].

The most critical step in building a knowledge graph from text is information extraction (IE). The language understanding capability of today’s large language models (LLMs) is already sufficient for this task.

Healthcare is an important application field of knowledge graphs. Xie Zhongrang constructed a disease-specific knowledge graph from electronic medical records and public medical knowledge graphs[3]. Dai Pingping built an influenza knowledge graph from 4,421 outpatient influenza records of a hospital[4]. Chu Xiaolong designed query meta-operations for medical-record knowledge graphs and a query-oriented semantic model composed of these meta-operations[5]. Chen Junjie, drawing on the feature representation and semantic modelling capability of deep learning for unstructured text, proposed a knowledge extraction and fusion method for the field of prosthodontics[6]. Yang Hong combined a medical knowledge graph rich in professional diagnostic knowledge with a pre-trained language model strong in contextual semantic understanding, and proposed an intelligent TCM syndrome differentiation method based on the two[7]. Overall, existing medical knowledge graph research takes professional medical materials and standardized physician-written records as its main corpus; the construction of knowledge graphs from colloquial patient diaries still lacks studies that can be directly followed. That is where the value of this paper lies.

Taking a patient’s frozen shoulder treatment diary as the data source, this paper uses the cloud-based Doubao LLM for information extraction, writes the resulting arrays into a Neo4j graph database to form a knowledge graph with 103 nodes and 127 relationships, operates the data with Cypher (a graph query language), and presents information such as “all factors effective for frozen shoulder” in graph form. (The dataset and source code of this paper are openly available at https://github.com/zhangleye/Knowledge-graph.)

# 2 Introduction to Knowledge Graph and Information Extraction

## 2.1 Knowledge Graph

A knowledge graph is a structured semantic knowledge network that describes concepts in the physical world and their interrelations by means of visualization techniques[8]. A knowledge graph uses a graph database as its underlying storage and query engine.

A graph database differs from a relational database. A relational database stores data in two-dimensional tables of rows and columns, each row being a record and each column an attribute, and builds inter-table relations through primary and foreign keys; it suits structured data with simple relations, such as financial systems and order management. A graph database represents data with nodes (entities) and edges (relationships); nodes and edges may carry properties, and relationships are stored explicitly, which suits highly interconnected data with complex relations, such as social networks and knowledge graphs.

Neo4j is one of the most widely used graph databases. It provides a friendly graphical interface and stores and queries complex relational data as nodes, relationships and properties[9]. It is highly intuitive, representing nodes and relationships through a graphical interface.

## 2.2 Information Extraction

Information extraction is the technique of extracting the key information from messy text and turning it into structured data. It is the core bridge in natural language processing that connects unstructured text with machine-readable knowledge.

In the past, building a knowledge graph required extensive manual involvement, such as writing rule templates, annotating data and fine-tuning models, which was costly and inefficient. With the development of LLMs, their powerful semantic understanding and contextual summarization allow entity discovery, relation identification and attribute completion to be performed without fine-tuning, under zero-shot or few-shot conditions[10]. It can be said that knowledge graph construction has now essentially reached the level of automation.

# 3 Extracting Information from the Treatment Diary to Build the Knowledge Graph

## 3.1 Task Description

The input is a Word-format frozen shoulder treatment diary written in colloquial, non-professional medical language. Most sentences are declarative and some are interrogative; elliptical sentences are frequent and the wording is casual. The document has 105 paragraphs and 4,232 characters, and contains 9 pictures. In most cases, one paragraph corresponds to one independent semantic unit.

The extraction task is defined as follows: given the text and an extraction schema, output a record set R = {(thing, disease, effect, record)}, where thing is the subject that acts on the disease, such as a drug, food, behavior or daily routine; disease is restricted to frozen shoulder and triceps brachii soreness; effect is restricted to effective, ineffective and aggravating; and record is an excerpt of the source sentence supporting the record.

The difficulties concentrate in four respects. The first is ellipsis: for example, “ dextromethorphan: no analgesic effect” omits “for frozen shoulder”, and the missing component has to be supplied from context. The second is negation: “does not trigger ”and “does not aggravate ” should be classified as ineffective, whereas a literal reading would put them under aggravating and invert the meaning. The third is synonymy: frozen shoulder may be written as “omarthritis”, “shoulder pain” or “shoulder joint pain”. The fourth is multiple relations in one sentence: “parallel-bar exercise was forbidden because it triggered frozen shoulder, whereas pull-ups did not.” contains two relations of opposite direction, which are split into two records that still share the same source sentence.

## 3.2 Hardware and Software Environment

The operating system is Windows 11; the software versions are Python 3.12.4 and Neo4j Desktop 2.3.1. The CPU is an AMD Ryzen 5 2600 with 64 GB of DDR4 memory and an RTX 4060 Ti 16 GB GPU. The cloud model used for extraction is doubao-seed-2-1-lite.

## 3.3 Extracting Information from the Diary

### 3.3.1 Extraction Workflow

The Word text is read and split into chunks; each chunk is sent to the cloud Doubao LLM to output a JSON array; after local validation the records are merged and de-duplicated, and written out as JSON and CSV. The workflow is shown below:

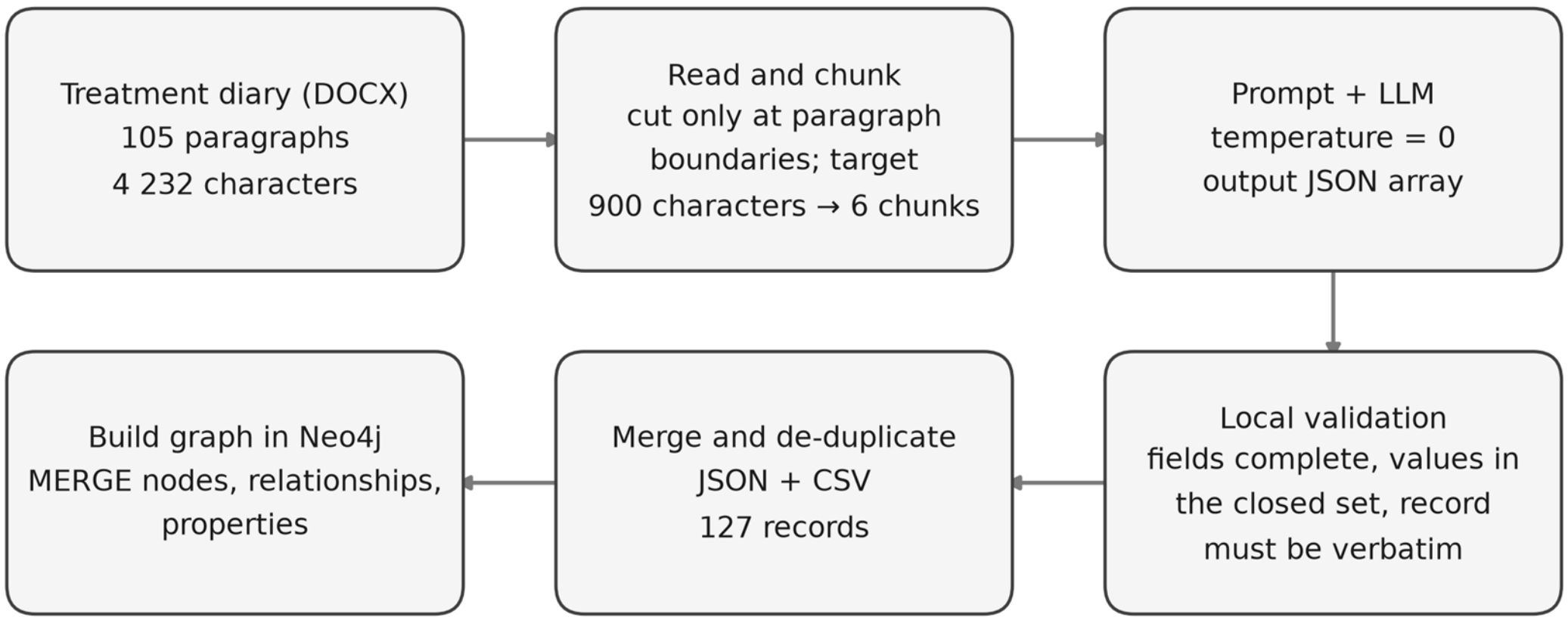

**Fig.2 Flow of extraction and graph construction**

Because the LLM task here is a single-turn question answering with text input and text output, whose steps and boundaries are known in advance, agent technology is not required.

Extraction quality is ensured by a “schema + examples” constraint, and the task can be completed without fine-tuning.

### 3.3.2 Text Reading and Chunking

The Word document is read with the python-docx library.

Chunking follows paragraph boundaries. Paragraphs are accumulated in order, and a break is inserted before the paragraph at which the accumulated length would exceed 900 characters; a paragraph is therefore never cut in half, and a record never spans two chunks. A length of 900 characters is what the model handles stably in a single pass: shorter chunks increase the number of calls, while longer ones make the model unstable, with more missed extractions and drift. The 105 paragraphs were finally split into 6 chunks, the shortest 105 characters, the longest 894, and 721 on average.

### 3.3.3 System Prompt

The prompt first states: “You are a knowledge graph information extractor in the healthcare domain. The input is a fragment of a personal frozen shoulder treatment diary, and the output is a JSON array.”

The field definitions of the JSON array and the extraction rules are then given.

**Table 1 Field definitions and extraction rules**

| Field | Value | Extraction rule |
| --- | --- | --- |
| thing | Minimal name | The subject that acts on the disease — drug, food, behavior, device, daily routine, etc.; doses, times and evaluations are excluded |
| disease | Frozen shoulder / triceps brachii soreness | Normalized by a mapping table: omarthritis, shoulder pain, shoulder joint pain are mapped to the former; sore arm, muscular soreness to the latter |
| effect | Effective / ineffective / aggravating | relief, analgesia, improvement are mapped to effective; no use, does not trigge, no aggravation to ineffective; trigger, induce, lead to to aggravating |
| record | Source sentence | One continuous excerpt of the source text supporting the record; it must be quoted verbatim, without paraphrase, concatenation or altered punctuation |

Finally, three examples are provided, covering respectively the splitting of multiple relations in one sentence, the classification of negation as ineffective, and the completion of an elliptical sentence from context. One of them is as follows:

Input: “On 25 May 2021, parallel-bar exercise was forbidden because it triggered frozen shoulder, whereas pull-ups did not.”

```
[{"thing":" parallel-bar exercise ","disease":" frozen shoulder ","effect":" aggravating ","record":" On 25 May 2021, parallel-bar exercise was forbidden because it triggered frozen shoulder "},
 {"thing":" pull-ups ","disease":" frozen shoulder ","effect":" ineffective ","record":" On 25 May 2021, parallel-bar exercise was forbidden because it triggered frozen shoulder, whereas pull-ups did not "}]
```

### 3.3.4 Chunk-wise Extraction and Result Merging

Each chunk is passed to the LLM for extraction and validation. The extraction result of a chunk is a list with several elements, each of which (one extracted record) is a dictionary of four key-value pairs. Once all chunks have been processed, the records are merged and de-duplicated by the four columns (thing, disease, effect, record).

**Table 2 Statistics of extraction and graph construction**

| Item | Value |
| --- | --- |
| Paragraphs / characters | 105 paragraphs / 4,232 characters |
| Chunks | 6 (shortest 105, longest 894, average 721 characters) |
| Extracted records | 127 (127 before de-duplication) |
| Records failing validation | 0 |
| Extraction time | 43 s |
| Distribution of effects | effective 59, ineffective 49, aggravating 19 |
| Distribution of diseases | frozen shoulder 109, triceps brachii soreness 18 |
| Graph size | 103 nodes (101 thing, 2 disease), 127 relationships |

The most frequent subjects are tramadol (6 records), pramipexole (4), pull-ups (3), estazolam (3) and etofenamate gel (3), consistent with the medications and exercises that recur throughout the diary.

### 3.3.5 Examples of Extracted Records

**Table 3 Examples of extracted records**

| No. | thing | disease | effect | record (verbatim excerpt) |
| --- | --- | --- | --- | --- |
| 1 | Tramadol | frozen shoulder | effective | *One tramadol tablet is needed to relieve the pain.* |
| 2 | Creatine | frozen shoulder | aggravating | *Creatine and protein powder aggravate frozen shoulder, so stop taking them.* |
| 3 | Protein powder | frozen shoulder | aggravating | *Creatine and protein powder aggravate frozen shoulder, so stop taking them.* |
| 4 | Creatine | triceps brachii soreness | effective | *On 4 November 2026, 3 g of creatine completely controlled the muscle soreness; it is a specific remedy.* |
| 5 | Dextromethorphan | frozen shoulder | ineffective | *Dextromethorphan: no analgesic effect.* |

Table 3 selects several representative records. Rows 2 and 3 come from the same sentence, “Creatine and protein powder aggravate frozen shoulder, so stop taking them”: the model split the two coordinated subjects into two records that share one piece of evidence, showing that the rule for splitting multiple relations in one sentence works. Row 5 has no disease in the source text; the model supplied frozen shoulder from context and classified the effect as ineffective, showing that ellipsis completion and negation handling do not interfere with each other. The same subject may act in opposite directions on the same disease: creatine aggravates frozen shoulder, yet is effective for triceps brachii soreness. The model is thus fully competent for this task.

## 3.4 Building the Knowledge Graph

### 3.4.1 Graph Schema

There are two node types, thing and disease, and one relationship type, EFFECT, directed from thing to disease. The relationship carries two properties: name stores the effect value, and record stores the source excerpt. Any relationship can be traced back to the diary sentence through record. The schema is shown below:

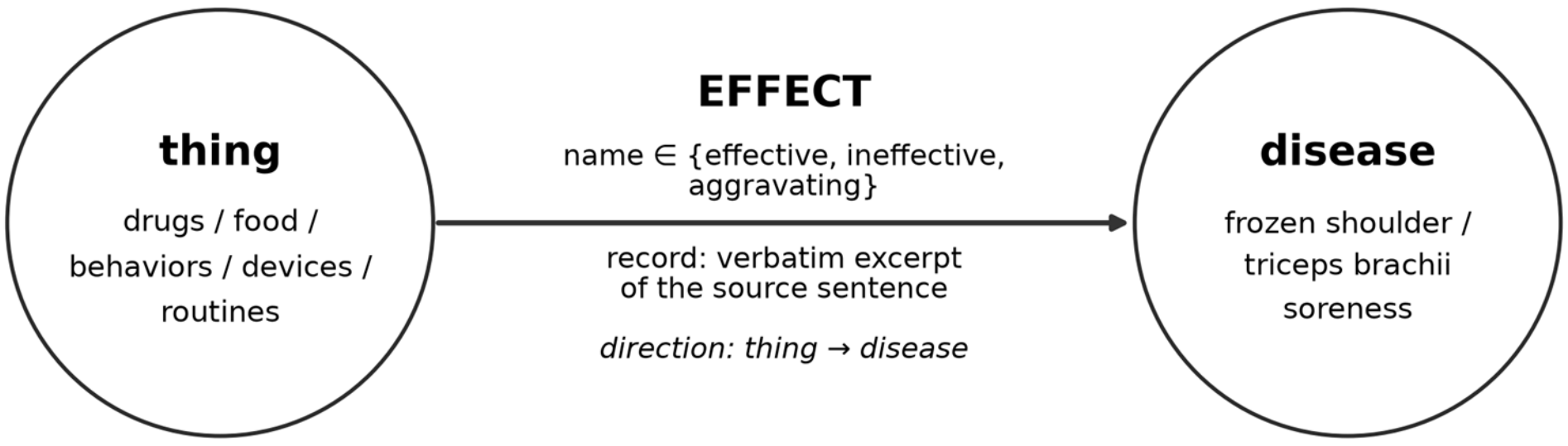

**Fig.3 Schema of the knowledge graph**

### 3.4.2 Graph Construction

The graph is built with the Neo4j Python driver, connecting to neo4j://localhost:7687, reading the CSV line by line and executing MERGE within a transaction:

```
MERGE (t:thing {name: $thing})
MERGE (d:disease {name: $disease})
MERGE (t)-[:EFFECT {name: $effect, record: $record}]->(d)
```

The execution produces 101 thing nodes, 2 disease nodes and 127 EFFECT relationships.

### 3.4.3 Information Query

(1) To obtain “all factors effective for frozen shoulder”, a single Cypher statement suffices:

```
MATCH p=(:thing)-[:EFFECT{name:'effective'}]->(:disease {name:'frozen shoulder'}) RETURN p
```

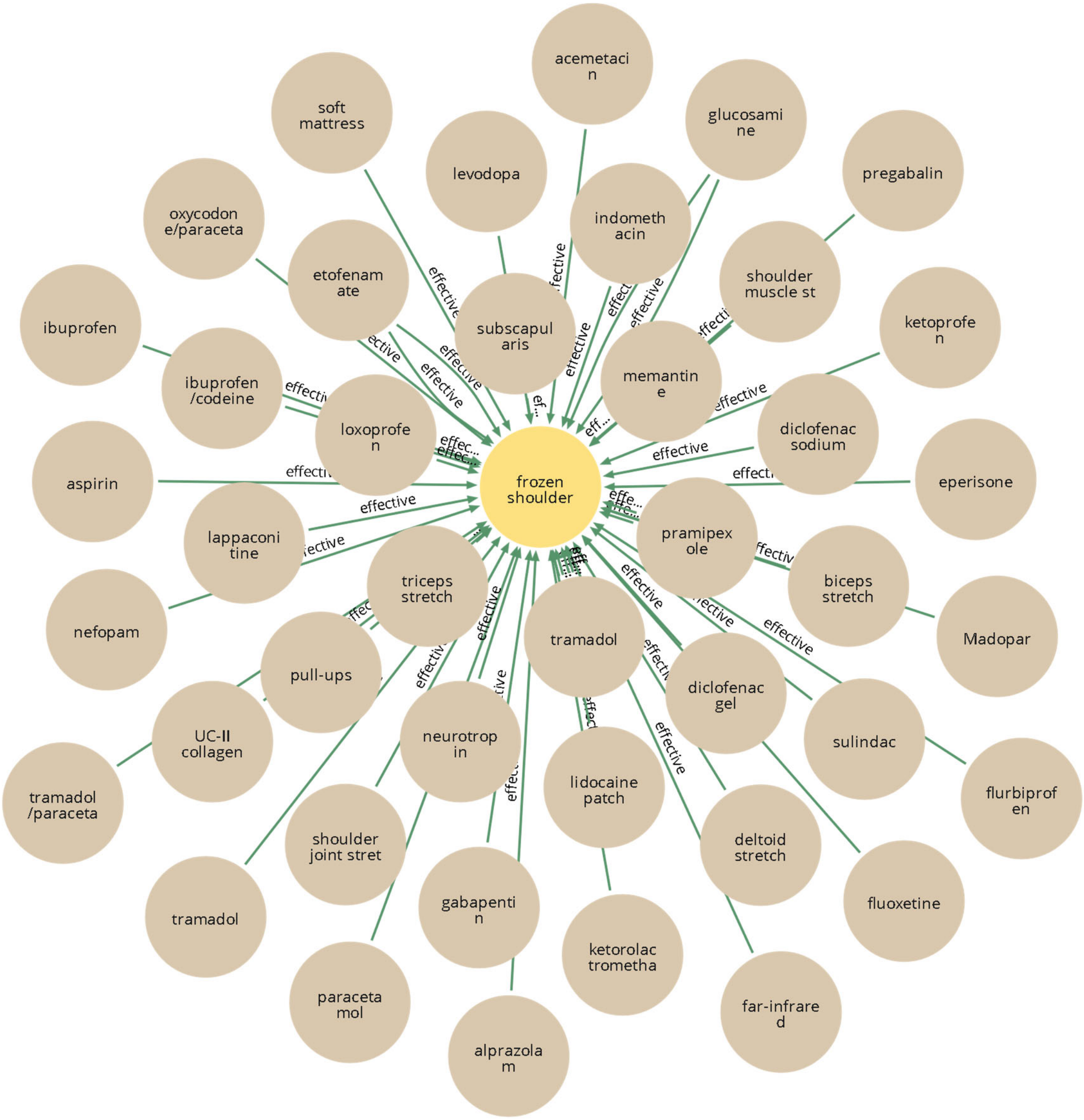

**Fig.4 All effective factors for frozen shoulder**

(2) To obtain “all factors that aggravate frozen shoulder or triceps brachii soreness”, a single Cypher statement retrieves all of them:

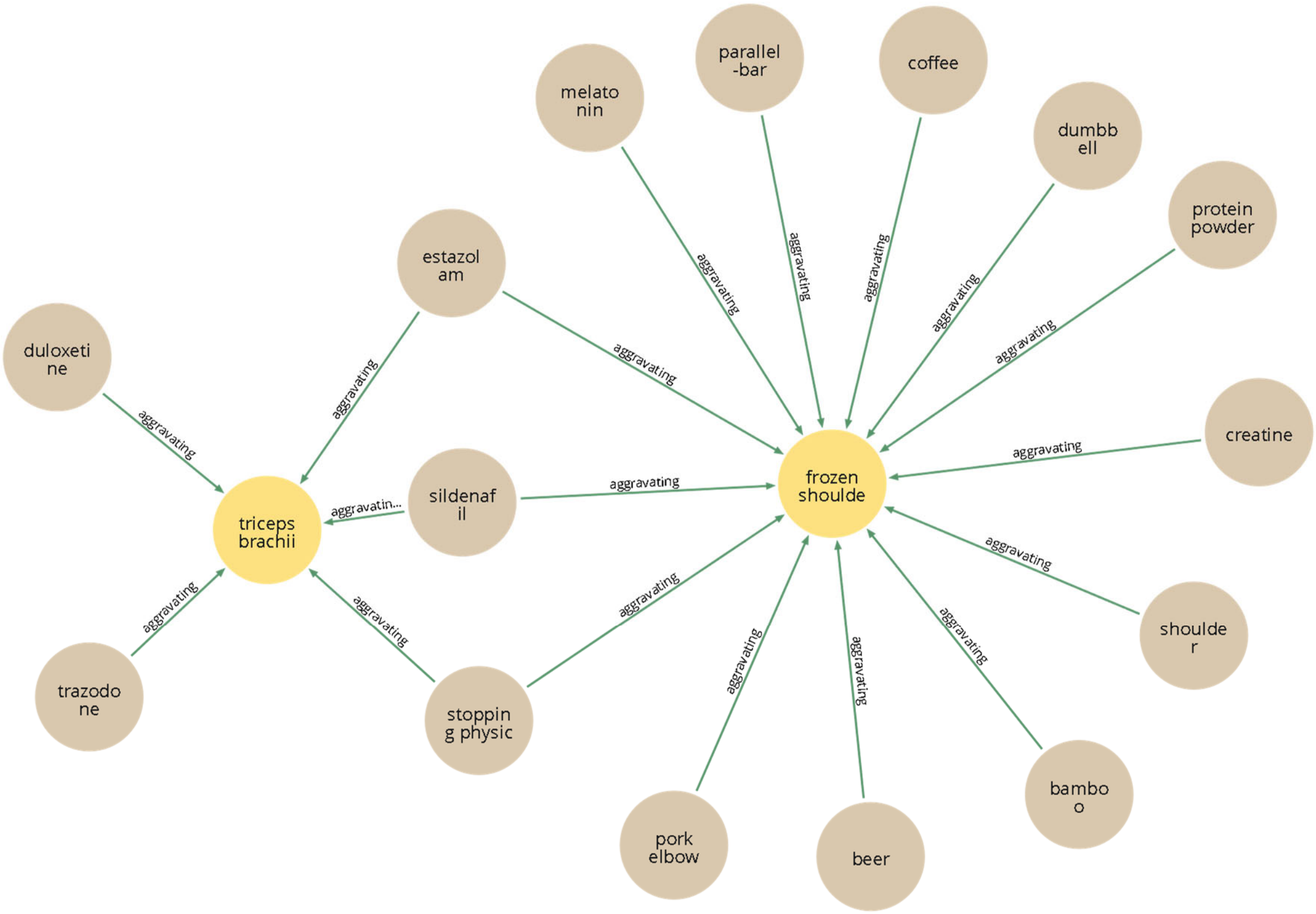

**Fig.5 All aggravating factors for frozen shoulder or triceps brachii soreness**

# 4 Conclusion

Based on LLM-based information extraction, this paper turns a colloquial frozen shoulder treatment diary into a knowledge graph that is of great value to the patient.

The approach deliberately avoids advanced models and complex pipelines: only a lightweight model of the Doubao Seed 2.1 series is used, whose price per million tokens is one tenth that of the flagship model, in pursuit of cost-effectiveness and low latency; extraction is a single-turn question answering; the evidence must be quoted verbatim; validation is performed in local code; and chunking with resumable checkpoints allows a long text to be interrupted and re-run. As a result, 6 chunks produced 127 records within 43 s, all of which passed validation; written into Neo4j, they form a graph of 103 nodes and 127 relationships, from which Cypher directly retrieves visualized information such as “all factors effective for frozen shoulder”.

For treatment diaries of other chronic diseases, this pipeline only requires changing the system prompt of the LLM and the disease synonym mapping table; the rest of the code needs no modification.